\documentclass[10pt,a4paper,twocolumn]{article}

\usepackage[T1]{fontenc}
\usepackage[hmargin=0.63in,vmargin=0.72in]{geometry}
\usepackage{amsmath}
\usepackage{newtxtext,newtxmath}
\usepackage{bm}
\usepackage{microtype}
\usepackage{graphicx}
\usepackage[table]{xcolor}
\usepackage{booktabs,tabularx}
\usepackage[labelfont=bf,labelsep=period,singlelinecheck=false]{caption}
\usepackage{cite}
\usepackage{etoolbox}
\usepackage{flushend}
\usepackage{needspace}
\usepackage[hidelinks]{hyperref}

\apptocmd{\thebibliography}
  {\setlength{\itemsep}{2.5pt}\setlength{\parsep}{0pt}}{}{}

\hypersetup{
  pdftitle={Distortion-Aware Inversion for Training-Free High-Resolution Editing},
  pdfauthor={Xin Zhang, Yujiao Yang, Linghao Shen},
  pdfkeywords={High-resolution image editing, diffusion inversion, pixel diffusion, training-free method}
}

\renewenvironment{abstract}
  {\par\noindent\textbf{\abstractname.}\enspace\ignorespaces}
  {\par}

\title{Distortion-Aware Inversion for\protect\\ Training-Free High-Resolution Editing}
\author{%
  Xin Zhang\textsuperscript{\ensuremath{\dagger},1}\qquad
  Yujiao Yang\textsuperscript{\ensuremath{\dagger}}\qquad
  Linghao Shen\textsuperscript{\ensuremath{\star}}}
\date{}

\makeatletter
\newcommand{\reporttitle}{%
  {\LARGE\bfseries\@title\par}
  \vspace{10pt}
  {\large\@author\par}}
\makeatother

\begin{document}
\twocolumn[{%
  \centering
  \reporttitle
  \vspace{5pt}
  {\textsuperscript{\ensuremath{\dagger}} School of Informatics, Xiamen University\quad
   \textsuperscript{\ensuremath{\star}} Advanced Technology Center, Sony (China) Ltd.\par}
  \vspace{13pt}
  \begin{minipage}{0.92\textwidth}
    \begin{abstract}
Existing image editors struggle to scale to high resolutions due to training-resolution constraints and computational costs. 
A natural solution is to perform semantic editing at low resolution (LR) and subsequently reconstruct the details at high resolution (HR). 
However, LR editing not only loses fine-grained details through downsampling, but also introduces editor-induced distortions that alter the source appearance. 
We observe that these distortions can be approximated by applying a no-op instruction with the same editor. Based on this insight, we propose an inversion-based, training-free framework for high-resolution image editing.
We first perform distortion-aware inversion of the HR source using the distorted LR, obtaining a starting state that captures source details under the editor-induced distortion.
We further refine the inversion state through line-search-based tuning, as better HR reference reconstruction leads to improved HR editing quality. The optimized state is then combined with the LR editing result by PiD to produce the final HR edit. Our framework requires neither parameter updates nor editor-specific high-resolution training and improves HR reconstruction fidelity.
    \end{abstract}
  \end{minipage}\par
  \vspace{12pt}
  \begin{minipage}{\textwidth}
    \centering
    \captionsetup{hypcap=false}
    \includegraphics[width=0.78\linewidth]{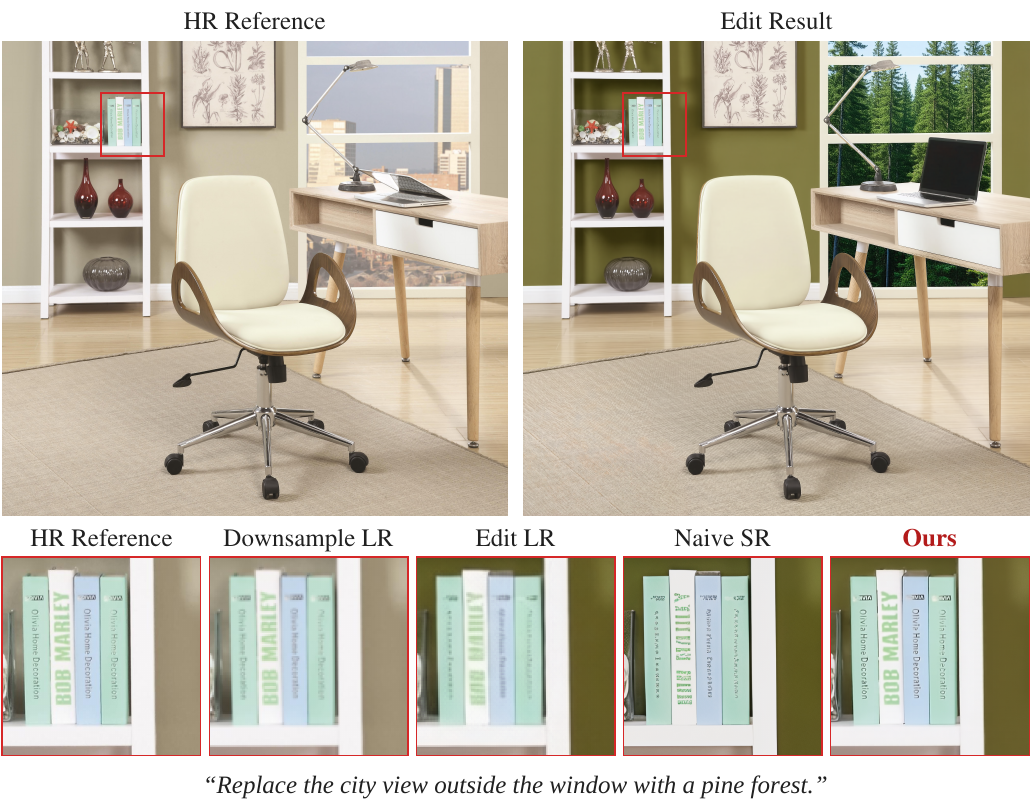}
    \captionof{figure}{Image edit model introduces distortions in unedited regions (Edit LR) beyond the detail loss in Downsample LR. Naive super-resolution hallucinates false details due to distortions, whereas our method faithfully restores fine details from the HR reference while preserving the intended edit.}
    \label{fig:teaser}
  \end{minipage}\par
  \vspace{10pt}
}]
\footnotetext[1]{This work was done during an internship at Sony (China) Ltd.}
\begingroup
\renewcommand{\thefootnote}{}
\footnotetext[2]{Corresponding author: Linghao Shen
  (\href{mailto:marka.shen@sony.com}{marka.shen@sony.com})}
\endgroup

\begin{figure*}[!t]
    \centering
    \includegraphics[width=0.95\textwidth]{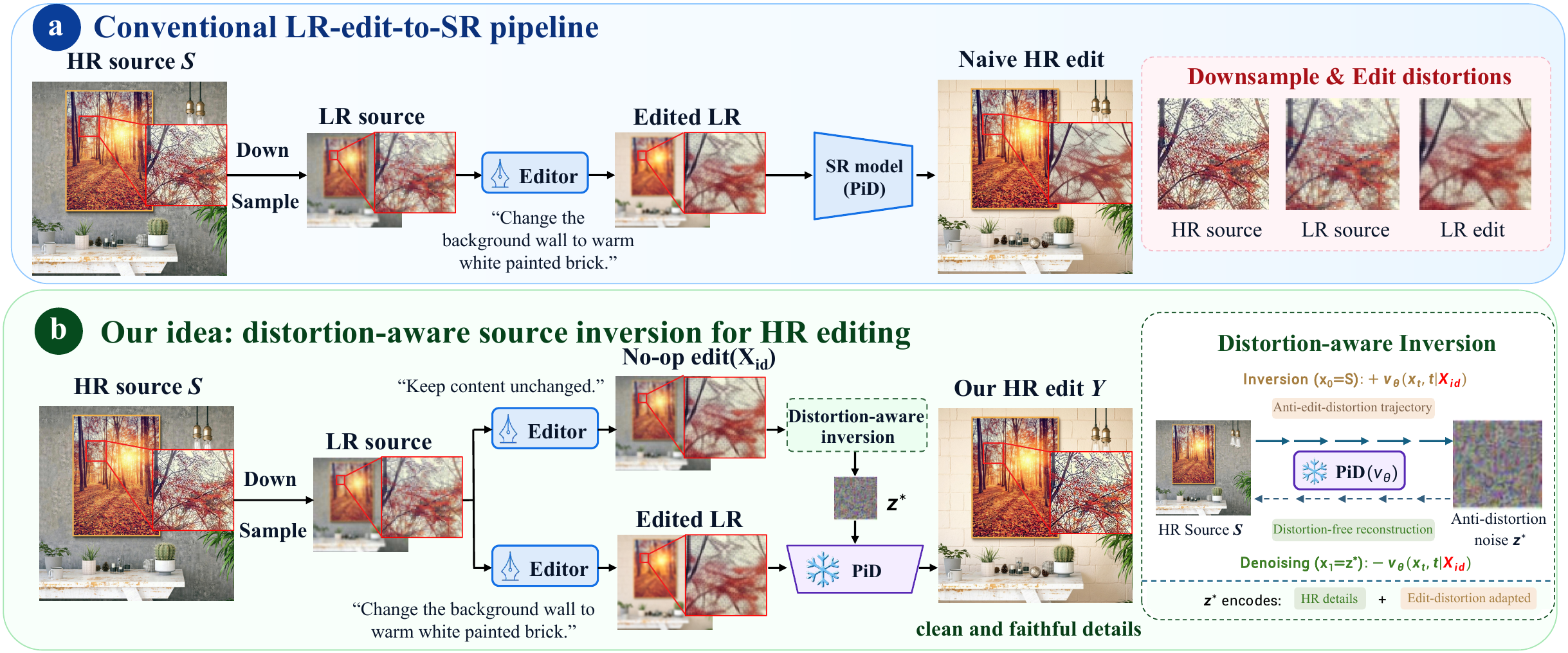}
    \caption{DINE pipeline. (a) Conventional LR-edit-to-SR inherits editor-induced distortions and produces inconsistent fine-grained details. (b) Our method explicitly accounts for these distortions through inversion for faithful HR detail reconstruction.}
    \label{fig:pipeline}
\end{figure*}

\section{Introduction}
\label{sec:intro}

High-resolution (HR) image editing requires both accurate semantic modification and faithful preservation of fine-grained source details such as textures, edges, and small structures. Recent instruction-based diffusion models have made controllable image editing increasingly effective~\cite{brooks2023instructpix2pix,hertz2023prompttoprompt,sheynin2024emuedit}. However, most existing editors operate at around 1K resolution, making direct 2K/4K HR editing prone to quality degradation~\cite{rombach2022ldm,du2024demofusion,he2024scalecrafter}.

A natural strategy is to adapt pretrained models to the HR domain by tile processing~\cite{kim2026editcrafter,lee2026scaleedit}. Although effective, tile editing introduces boundary artifacts and extra tile-wise optimization computation. 
Moreover, EditCrafter~\cite{kim2026editcrafter} can be difficult to tune due to coupled semantic modification and detail preservation. ScaleEdit~\cite{lee2026scaleedit} instead transfers HR trajectory discrepancies to the corresponding Low Resolution (LR) editing trajectory, which may limit to small editing magnitude.

An alternative is to perform semantic editing at LR, followed by generative Super-Resolution (SR)~\cite{wang2024stablesr,lin2024diffbir,yue2023resshift,yue2025invsr}.
However, this decomposition suffers from a fundamental information mismatch. Downsampling primarily removes high-frequency information, whereas generative editing can additionally hallucinate content (Fig.~\ref{fig:teaser}) that should remain unchanged~\cite{ren2025fds,freqedit}. Consequently, direct SR on the LR editing result is suboptimal, as HR detail reconstruction is conditioned on an image already affected by editor-induced distortion.

We instead explicitly account for the distortion by the LR editor while maintaining the decomposition of semantic editing and HR detail reconstruction. The key insight is that the editor-induced distortion can be approximated by passing the LR reference image through the editor with a no-op instruction. We then obtain a staring state by inverting the original HR source with the distorted LR reference as the condition of PiD~\cite{lu2026pid}. By incorporating the distortion into the HR inversion process, though this state resembles noise, it encodes not only HR source details but also the information required to compensate for the corresponding distortion during HR reconstruction. We further observe that improving HR reference reconstruction leads to better HR editing quality, motivating line-search-based state optimization to refine the encoded HR details. Finally, the optimized inversion state is combined with the actual LR editing result and fed to PiD to produce the HR edit. The proposed framework is entirely training-free and requires neither modification of the pretrained editor nor additional training of PiD.

Our main contributions are as follows:
(1) We propose DINE: \textbf{D}istortion-aware \textbf{IN}version for training-free high-resolution \textbf{E}diting (Fig.~\ref{fig:pipeline}) that separates LR semantic editing from HR detail reconstruction.
(2) We introduce distortion-aware HR inversion, where editor-induced distortion is approximated with a no-op instruction before inverting the HR reference, and further refine the inversion state through line search.
(3) DINE enables high-quality 4K image editing by correcting editor-induced distortions while preserving more fine-grained source details. It improves unedited-region PSNR by 2.82\,dB over the best baseline and achieves a distortion correction gain (DCG) of +2.29\,dB, whereas all compared baselines yield negative DCG.

\begin{figure*}[!t]
    \centering
    \includegraphics[width=0.98\textwidth]{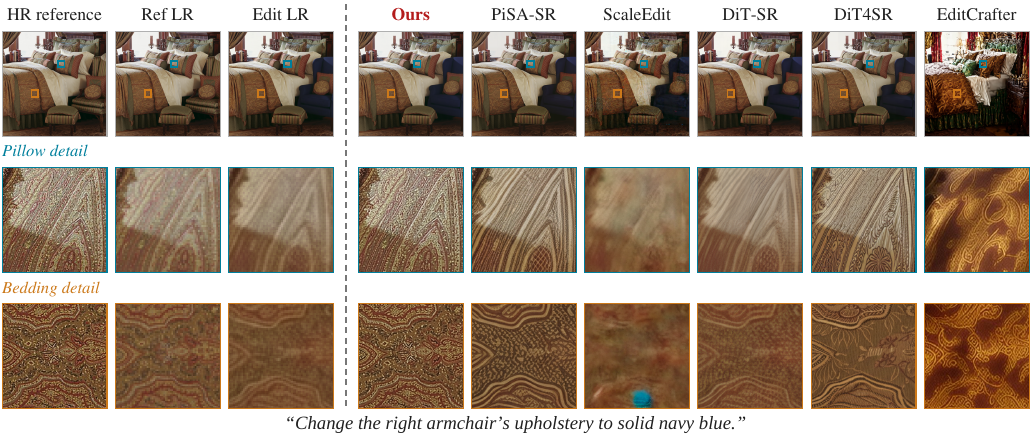}
    \caption{Qualitative comparison of different methods. Our method preserves fine textures while maintaining the intended edit.}
    \label{fig:benchmark-main}
\end{figure*}

\section{Methodology}
\label{sec:method}

\subsection{Problem Formulation and Overview}
\label{sec:overview}

Given a HR source image $S$ and an editing instruction
$u$, we seek an HR image $Y$ that follows $u$ while preserving source
details compatible with the edit. Let $\mathcal E$ be the editing model and $X_s=D(S)$ denote the downsampled
LR source, $X_e = \mathcal E(X_s)$ is the LR edited image. 
Conditioning on $X_e$ gives
\begin{equation}
  p(Y\mid S,u)
  =
  \int p(Y\mid S,X_e,u)\,p(X_e\mid S,u)\,dX_e.
  \label{eq:edit-marginal}
\end{equation}
Generally, $X_s$ retains the main semantic information required for editing such that $p(X_e\mid S,u) \approx p(X_e\mid X_s,u)$. Further, $X_e$ and its caption $c_e$ provide more direct guidance for HR generation than $u$. Therefore:
\begin{equation} \label{eq:two-stage-expectation}
  p(Y\mid S,u)\approx
  \mathbb{E}_{X_e\mid X_s,u}
  \left[p_{\mathrm{HR}}(Y\mid S,X_e,c_e)\right],
\end{equation}
which indicates a decomposition into LR semantic editing and HR fine-grained detail recovering from $S$. 

However, existing methods mainly focus on modeling $p_{\mathrm{HR}}(Y\mid S,X_e,c_e)$ while treating $X_e$ as a reliable condition, overlooking the editor-induced distortions introduced through $p(X_e\mid X_s,u)$ (Fig.~\ref{fig:teaser}). As a result, HR generation may inherit distortions in $X_e$ that are inconsistent with the source $S$, limiting reconstruction fidelity. We instead approximate these distortions with a no-op edit from $\mathcal E$ and invert $S$ under the resulting condition, enabling HR details reconstruction while accounting for editor-induced distortions. We further refine the inversion starting state using reconstruction errors of $S$ and reuse the optimized state for actual editing, with all model parameters kept frozen.

\subsection{Conditional Pixel Generation with PiD}
\label{sec:pid}

We use PiD~\cite{lu2026pid} as the HR generator. Built on PixelDiT~\cite{yu2026pixeldit}, it conditions on caption $c$ and
receives the latent $E(X)$ of an LR image $X$ encoded by an image encoder $E$ through an adapter.
$\mathrm{PiD}(z\mid X,c)$ denotes the complete deterministic sampling process from a starting state $z$:
\begin{equation}
  \begin{aligned}
    \frac{dx_t}{dt}&=v_\theta(x_t,t\mid X,c),&
    Y=\mathrm{PiD}(z\mid X,c),
  \end{aligned}
  \label{eq:pid-decoding}
\end{equation}
where $v_\theta$ is the conditional velocity field,
$z,x_t,Y\in\mathbb{R}^{3\times H\times W}$, and $H,W$ are the target dimensions. The LR encoding conditions generation, while the starting state and output share HR pixel coordinates, supporting the subsequent state updates using pixel reconstruction residuals.

\subsection{Source Inversion under Editing Distortions}
\label{sec:inversion}

To encourage PiD recovers source details under editor-induced distortion, we invert
the HR source conditioned on a no-op edited LR $X_{id}$. Using the same editor
$\mathcal E$ with a content-preserving instruction $u_{\mathrm{id}}$,
we obtain the $X_{\mathrm{id}}$ and estimate the starting state $z_{\mathrm{inv}}$:
\begin{equation}
  \begin{aligned}
    X_{\mathrm{id}}&=\mathcal E(X_s,u_{\mathrm{id}}),&
    z_{\mathrm{inv}}=
    \mathcal I_\theta(S\mid X_{\mathrm{id}},c_{\mathrm{id}}).
  \end{aligned}
  \label{eq:unchanged-edit}
\end{equation}
Here, $c_{\mathrm{id}}$ is the source caption and $\mathcal I_\theta$
denotes any numerical inversion method, targeting
\begin{equation}
  \mathrm{PiD}(z_{\mathrm{inv}}\mid X_{\mathrm{id}},c_{\mathrm{id}})
  \approx S.
  \label{eq:conditional-inversion}
\end{equation}
We later reuse this state for actual editing, assuming that no-op and
actual edits from the same editor share similar bias patterns in regions
that should be preserved.

Specifically for numerical inversion, we use FireFlow's midpoint velocity reuse
strategy~\cite{deng2025fireflow}. Let
$v_{\mathrm{id}}(x,t)=
v_\theta(x,t\mid X_{\mathrm{id}},c_{\mathrm{id}})$.
On the grid $t_i=ih$, $h=1/8$, we initialize
$x_1=(1-t_1)S+t_1\epsilon$, with
$\epsilon\sim\mathcal N(0,I)$ fixed within each run. For
$i=1,\ldots,7$, we update
\begin{equation}
  \begin{aligned}
    \hat x_{i+\frac12}&=x_i+\tfrac h2\hat v_i,&
    x_{i+1}=x_i+h\,v_{\mathrm{id}}\!
    \left(\hat x_{i+\frac12},t_i+\tfrac h2\right).
  \end{aligned}
  \label{eq:fireflow-update}
\end{equation}
The first step uses $\hat v_1=v_{\mathrm{id}}(x_1,t_1)$; subsequent steps reuse the preceding midpoint velocity until the final step. 

\subsection{Reconstruction Refinement through Line Search}
\label{sec:refinement}

We observe that better reconstruction of $S$ through inversion empirically leads to
better preservation of fine-grained details in $Y$.
This motivates refining $z_{\mathrm{inv}}$ by further improving HR source reconstruction.
Numerical inversion leaves substantial reconstruction errors, but gradient-based optimization requires expansive backpropagation through the full sampling process. We therefore adopt a forward-only line search~\cite{nocedal2006numerical} to efficiently refine $z_{\mathrm{inv}}$.
Let
$\mathrm{PiD}_{\mathrm{id}}(z)=
\mathrm{PiD}(z\mid X_{\mathrm{id}},c_{\mathrm{id}})$.
Starting from $z_0=z_{\mathrm{inv}}$, we form a search candidate using the pixel-wise
reconstruction residual:
\begin{equation}
  \begin{aligned}
    r_k&=S-\mathrm{PiD}_{\mathrm{id}}(z_k),&
    \widetilde z_k=z_k+\alpha_k r_k.
  \end{aligned}
  \label{eq:state-proposal}
\end{equation}
The residual captures differences between the reconstruction and source,
but feeding it back into the starting state not necessarily improve the result.
We therefore decode each candidate and accept it only when full-image
PSNR strictly increases; otherwise, the current state is retained.
Defining the full-image reconstruction MSE as
\begin{equation}
  \Phi(z)=
  \frac{1}{3HW}
  \left\|\mathrm{PiD}_{\mathrm{id}}(z)-S\right\|_F^2,
  \label{eq:reconstruction-mse}
\end{equation}
the acceptance rule is equivalent to accepting only candidates that
strictly reduce $\Phi$, ensuring
$\Phi(z_{k+1})\leq\Phi(z_k)$.

Upon optimized state $z^\star$ is obtained, we use the same PiD sampling procedure with $X_e,c_e$ to produce the HR edit: 
\begin{equation} Y=\mathrm{PiD}(z^\star\mid X_e,c_e),
\label{eq:condition-swap} \end{equation}
where $z^\star$ serves as a distortion-aware starting state enriched with source-specific HR details for the actual HR editing process. No additional model updates or training are required.

\section{Experiments}
\label{sec:experiments}

\begin{table*}[!t]
\centering
\caption{Comparison on 2K-edit and 4K-edit.
Bold and underline denote the best and second-best results,
respectively, ranked before rounding.
$\uparrow$ and $\downarrow$ indicate higher and lower values
are preferable, respectively.}
\label{tab:edit-baseline}
\renewcommand{\arraystretch}{1}
\setlength{\tabcolsep}{2.3pt}
\begin{tabularx}{\textwidth}{l*{2}{ccccc>{\centering\arraybackslash}X}}
\toprule
& \multicolumn{6}{c}{\textbf{2K-edit}}
& \multicolumn{6}{c}{\textbf{4K-edit}} \\
\cmidrule(lr){2-7}\cmidrule(lr){8-13}
Method
& PSNR$\uparrow$
& LPIPS$\downarrow$
& HaarPSI$\uparrow$
& DISTS$\downarrow$
& EC2EC$\uparrow$
& DCG$\uparrow$
& PSNR$\uparrow$
& LPIPS$\downarrow$
& HaarPSI$\uparrow$
& DISTS$\downarrow$
& EC2EC$\uparrow$
& DCG$\uparrow$ \\
\midrule
DiT-SR
& $\underline{21.55}$ & $0.31$ & $\underline{0.65}$
& $0.24$ & $\mathbf{0.98}$ & $\underline{-0.61}$
& $21.13$ & $0.33$ & $0.62$
& $0.28$ & $\underline{0.98}$ & $-0.53$ \\
PiSA-SR
& $20.60$ & $\underline{0.28}$ & $0.62$
& $\underline{0.22}$ & $0.96$ & $-1.82$
& $20.43$ & $0.32$ & $0.60$
& $0.26$ & $0.96$ & $-1.30$ \\
DiT4SR
& $19.72$ & $0.34$ & $0.58$
& $0.26$ & $0.96$ & $-2.15$
& $19.54$ & $0.41$ & $0.57$
& $0.30$ & $0.96$ & $-1.48$ \\
ScaleEdit
& $20.35$ & $0.43$ & $0.58$
& $0.30$ & $0.71$ & $-2.89$
& $20.41$ & $0.41$ & $0.58$
& $0.30$ & $0.75$ & $-1.75$ \\
EditCrafter
& $16.09$ & $0.42$ & $0.47$
& $0.30$ & $0.45$ & $-8.10$
& $15.85$ & $0.42$ & $0.48$
& $0.32$ & $0.40$ & $-6.79$ \\
PiD
& $20.55$ & $0.35$ & $0.61$
& $0.26$ & $\underline{0.98}$ & $-2.23$
& $\underline{21.35}$ & $\underline{0.32}$ & $\underline{0.64}$
& $\underline{0.26}$ & $\mathbf{0.99}$ & $\underline{-0.43}$ \\
\rowcolor{black!6}
\textbf{Ours}
& $\mathbf{23.90}$ & $\mathbf{0.21}$ & $\mathbf{0.77}$
& $\mathbf{0.18}$ & $0.96$ & $\mathbf{+1.09}$
& $\mathbf{24.17}$ & $\mathbf{0.20}$ & $\mathbf{0.78}$
& $\mathbf{0.19}$ & $0.96$ & $\mathbf{+2.29}$ \\
\bottomrule
\end{tabularx}
\end{table*}

\subsection{Experimental Setup}
\label{sec:exp-setup}

\paragraph*{Data and protocols.}
We select 50 HR images from LAION-HD~\cite{LAION_HD_REF}
and create 200 4K editing samples covering object
replacement, background modification, object addition,
and local attribute editing.
Their downsampled 2K counterparts yield 400 samples in total.
Baselines include DiT-SR~\cite{cheng2025ditsr},
PiSA-SR~\cite{sun2025pisasr}, DiT4SR~\cite{duan2025dit4sr},
ScaleEdit~\cite{lee2026scaleedit},
EditCrafter~\cite{kim2026editcrafter},
and conventional PiD~\cite{lu2026pid}.
Except for the text-conditioned EditCrafter, all methods
share LR editing references generated by downsampling each
source to one-quarter of its width and height, then editing
it with Qwen-Image-Edit-2511~\cite{wu2025qwenimage}.

\paragraph*{Implementation and metrics.}
We use non-distilled PiD with 25-step second-order
multistep DPM-Solver++~\cite{lu2025dpmsolverpp} with $\mathrm{CFG}=1$. 
HR inversion uses seven updates with eight $\hat v$ evaluations. Unless otherwise stated, line search runs for eight rounds with an initial step size of 0.2, multiplied by 1.5 upon acceptance (capped at 0.8) and halved upon rejection.
Without paired HR editing ground truth, following~\cite{lee2026scaleedit}, we evaluate PSNR,
LPIPS, HaarPSI, and DISTS on unedited regions identified with LangSAM~\cite{medeiros2023langsam}
assistance, sharing masks across methods.
EditCLIP's EC2EC~\cite{wang2025editclip} measures source-to-reference versus source-to-output edit consistency at LR.
Distortion correction gain is defined as
$\mathrm{DCG}=10\log_{10}(e_{\mathrm{edit}}/e_{\mathrm{out}})$,
where the errors are the unedited-region MSEs of the LR
editing reference and downsampled output against the
downsampled source.
Positive DCG indicates distortion correction.

\subsection{Benchmark Comparisons}
\label{sec:exp-benchmark}

Our method achieves the best fidelity across all four metrics at both resolutions (Table~\ref{tab:edit-baseline}), reducing LPIPS over PiD by 41.2\%/37.2\% at 2K/4K.
The HR reference constrains generative freedom in unedited
regions, supporting more faithful detail recovery.
Its DCG reaches $+1.09$/$+2.29$, versus negative values for all
baselines, indicating effective correction of distortions in the LR references.
Meanwhile, EC2EC remains around 0.96, comparable to PiSA-SR
and DiT4SR, preserving edit consistency.
Fig.~\ref{fig:benchmark-main} visually shows more faithful pillow and bedding textures given the armchair recoloring.

\subsection{Ablation Studies}
\label{sec:exp-ablation}

\begin{table}[t]
\centering
\caption{Ablation study of inversion conditions and reconstruction refinement.}
\label{tab:edit-ablation}
\setlength{\tabcolsep}{2pt}
\begin{tabular}{lcccccc}
\toprule
& \multicolumn{3}{c}{\textbf{2K-edit}}
& \multicolumn{3}{c}{\textbf{4K-edit}} \\
\cmidrule(lr){2-4}\cmidrule(lr){5-7}
Method
& LPIPS$\downarrow$
& DCG$\uparrow$
& EC2EC$\uparrow$
& LPIPS$\downarrow$
& DCG$\uparrow$
& EC2EC$\uparrow$ \\
\midrule
PiD
& $0.35$ & $-2.23$ & $0.98$
& $0.32$ & $-0.43$ & $0.99$ \\
\addlinespace[2pt]
S-LS0
& $0.25$ & $+0.10$ & $0.98$
& $0.25$ & $+1.02$ & $0.99$ \\
S-LS4
& $0.26$ & $+0.47$ & $\underline{0.99}$
& $0.25$ & $+1.04$ & $\underline{0.99}$ \\
S-LS8
& $0.25$ & $+0.50$ & $\mathbf{0.99}$
& $0.25$ & $+1.07$ & $\mathbf{0.99}$ \\
\addlinespace[2pt]
N-LS0
& $0.22$ & $+0.16$ & $0.95$
& $0.21$ & $+1.65$ & $0.95$ \\
N-LS4
& $\underline{0.22}$ & $\underline{+0.90}$ & $0.96$
& $\underline{0.21}$ & $\underline{+2.16}$ & $0.96$ \\
\rowcolor{black!6}
\textbf{N-LS8}
& $\mathbf{0.21}$ & $\mathbf{+1.09}$ & $0.96$
& $\mathbf{0.20}$ & $\mathbf{+2.29}$ & $0.96$ \\
\bottomrule
\end{tabular}
\end{table}

\paragraph*{Inversion conditions and line search.}
In Table~\ref{tab:edit-ablation}, S-LS$x$ and N-LS$x$
condition PiD during inversion on the LR source $X_s$
and the no-change editing result $X_{\mathrm{id}}$,
respectively; $x$ denotes subsequent line-search rounds.
S-LS0 lowers LPIPS and turns DCG positive relative to PiD,
supporting source inversion for fidelity.
N-LS8 further reduces LPIPS over S-LS8 by 18.3\%/19.5\%
at 2K/4K, suggesting that exposing inversion to
editor-induced distortions helps compensate for them.
From N-LS0 to N-LS8, DCG rises from $+0.16$/$+1.65$
to $+1.09$/$+2.29$, while LPIPS decreases and EC2EC
slightly improves.
Thus, line-search refinement strengthens distortion
correction while retaining edit consistency.

\paragraph*{Inversion steps.}
Table~\ref{tab:edit-steps} varies inversion steps without
line-search refinement, fixing the conditions to
$X_{\mathrm{id}}$ and $c_{\mathrm{id}}$.
Eight steps improve both PSNR and LPIPS over four;
sixteen offer marginal PSNR gains but worsen LPIPS
at both resolutions.
We therefore default to eight steps. 

\begin{figure}[!htbp]
    \centering
    \includegraphics[width=0.98\linewidth]{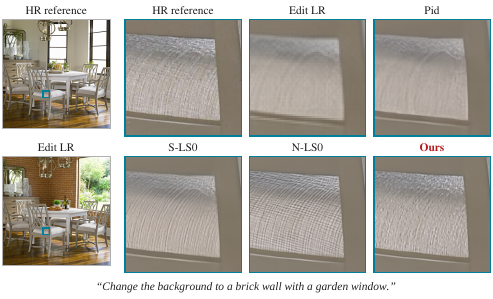}
    \caption{Qualitative ablation study. Our full model better restores correct fine textures.}
    \label{fig:cross-condition-transfer}
\end{figure}

\begin{table}[t]
\centering
\caption{Inversion-step ablation without refinement.}
\label{tab:edit-steps}
\setlength{\tabcolsep}{1pt}
\begin{tabularx}{\columnwidth}{l*{4}{>{\centering\arraybackslash}X}}
\toprule
Steps
& 2K-PSNR$\uparrow$
& 2K-LPIPS$\downarrow$
& 4K-PSNR$\uparrow$
& 4K-LPIPS$\downarrow$ \\
\midrule
4
& $20.89$ & $0.27$
& $22.12$ & $0.24$ \\
\rowcolor{black!6}
\textbf{8}
& $\underline{22.90}$ & $\mathbf{0.22}$
& $\mathbf{23.56}$ & $\mathbf{0.21}$ \\
16
& $\mathbf{22.99}$ & $\underline{0.25}$
& $\underline{23.56}$ & $\underline{0.23}$ \\
\bottomrule
\end{tabularx}
\end{table}

\Needspace{7\baselineskip}
\section{Conclusion}

We present DINE, a distortion-aware training-free framework for high-resolution image editing. By incorporating editor-induced distortions into HR inversion and refining through lightweight line search, DINE recovers source-specific HR details while preserving the intended LR edits. Without modifying or retraining the pretrained editor or PiD, DINE achieves substantially improved HR reconstruction and editing fidelity. Our results demonstrate that explicitly accounting editor-induced distortion is a simple yet effective way to bridge LR semantic editing and faithful HR reconstruction.

\begingroup
\raggedright
\interlinepenalty=10000

\endgroup
\flushcolsend
\clearpage
\end{document}